%% file: Archive.tex
\documentclass[10pt,twocolumn,letterpaper]{article}

\usepackage[algorithms]{wacv}
\usepackage{balance}
\usepackage{multirow}
\input{preamble}

\definecolor{wacvblue}{rgb}{0.21,0.49,0.74}
\usepackage[pagebackref,breaklinks,colorlinks,allcolors=wacvblue]{hyperref}

\def\wacvPaperID{*****}
\def\confName{WACV}
\def\confYear{2027}

\title{{\normalfont\normalsize\itshape Accepted to the 6th Workshop on Image/Video/Audio Quality Assessment in Computer Vision, VLM and Diffusion Model (WVAQ) at WACV 2027}\\[1.2em]
\textit{FourRestore}: Exploring Lightweight Architectures for Composite Image Restoration}

\author{
Aneesh Vyas, Judith Nkechinyere Njoku, Gregory Saul \! and \! Diksha Shukla\\
University of Wyoming, Laramie, WY, USA\\
{\small\texttt{\{avyas1, jnjoku, gsaul, dshukla\} @uwyo.edu
}}}

\begin{document}
\maketitle

\begin{abstract}
Composite image restoration must balance restoration quality and model complexity when recovering images affected by multiple degradations. We investigate lightweight architectural choices for scene-conditioned restoration through \textit{FourRestore}, a resolution-aware encoder-decoder combining local channel processing, window attention, and shared frequency-domain processing. At its deepest stage, a gated frequency module separates low- and high-frequency features and uses scene-conditioned prototype routing to generate amplitude and phase corrections. We study two guidance configurations: \textit{FourRestore-S} uses a frozen text encoder, while \textit{FourRestore-M} fuses text and degraded-image representations. On CDD-11, \textit{FourRestore-S} achieves 27.57~dB PSNR with 2.242M trainable parameters, while \textit{FourRestore-M} reaches 27.64~dB with 2.574M parameters. They use 62.5\% and 57.0\% fewer trainable parameters than the reproduced \textit{OneRestore} baseline, respectively. \textit{FourRestore-M} also improves upon \textit{FourRestore-Swin} by 0.77~dB while using approximately 45\% fewer trainable parameters. These results characterize the trade-offs among spatial processing, frequency modelling, guidance modality, and model size. Code: \href{https://github.com/aneesh-vyas/FourRestore}{https://github.com/aneesh-vyas/FourRestore}
\end{abstract}

\vspace{-0.35cm}

\section{Introduction}

Vision-based autonomous driving systems rely on high-quality imagery for reliable perception. Environmental degradations such as rain, haze, snow, and low-light conditions can compromise downstream tasks including object detection and scene understanding \cite{transweather, wgwsnet}. Image restoration is therefore important for robust autonomous perception, where computational efficiency is also critical for real-time deployment \cite{choi2019gaussian}.

Real-world images often contain multiple simultaneous degradations, making single-degradation restoration methods \cite{prenet, mirnet, mprnet, nafnet} less suitable for composite conditions. Applying specialist models sequentially requires identifying the degradations and increases processing complexity. The scene-conditioned \textit{OneRestore} framework \cite{onerestore} addresses this challenge through unified restoration across the 11 degradation categories of CDD-11, while \textit{OmniRestore} \cite{njoku2026omnirestore} advances restoration performance through multimodal guidance.

While \textit{OmniRestore} \cite{njoku2026omnirestore} achieves leading restoration performance on CDD-11, opportunities remain to investigate lightweight architectures that balance restoration quality and model complexity. Previous work has explored efficient attention mechanisms \cite{restormer, swin, swinir} and frequency-domain processing \cite{fourmer, fftformer} as alternatives to computationally expensive feature transformations. However, the effectiveness of combining these strategies within a lightweight, scene-conditioned composite restoration framework remains insufficiently explored. This motivates investigating how different spatial and frequency-domain operations can balance restoration quality and model complexity while retaining degradation-aware guidance.

To investigate these trade-offs, we present \textit{FourRestore}, a lightweight scene-conditioned restoration framework built upon \textit{OneRestore} \cite{onerestore}. The proposed architecture combines local channel processing, window-based attention, and adaptive frequency-domain operations across different feature resolutions. At deeper stages, a shared spectral module separates low- and high-frequency features and applies scene-conditioned prototype routing to adaptively modify their amplitude and phase representations. We additionally examine alternative feature-processing configurations and compare text-only and multimodal scene guidance to better understand their effects on restoration quality and model complexity.

Experiments on CDD-11 demonstrate competitive restoration quality
relative to the reproduced OneRestore baseline, with substantially
fewer trainable parameters. \textit{FourRestore-S} and \textit{FourRestore-M} reduce trainable parameters by 62.5\% and 57.0\%, respectively, relative to \textit{OneRestore}, with PSNR reductions of only 0.57 and 0.50 dB. Our architectural investigation highlights promising combinations of resolution-aware and adaptive spectral processing, providing insights into efficiency--quality trade-offs in composite image restoration.

\section{Related Work}
\label{sec:related}

\subsection{Single-Degradation Restoration}

Early deep learning approaches to image restoration were designed for a single degradation type, training specialist models on paired datasets of degraded and clean images. \textit{PReNet} \cite{prenet} demonstrated that strong deraining performance could be achieved with a compact recursive architecture by injecting the original input at each stage of a ResNet-style backbone, outperforming much larger specialist models at the time. \textit{MIRNet} \cite{mirnet} subsequently proposed a multi-scale residual architecture that combines high-resolution spatial detail with broader contextual features through selective kernel fusion, achieving state-of-the-art results across denoising, super-resolution, and image enhancement on real-world benchmarks. Subsequent multi-stage designs further advanced quality: \textit{MPRNet} \cite{mprnet} decomposed restoration into a sequence of cooperative sub-tasks, using cross-stage feature fusion and supervised attention to achieve substantial gains on rain, motion blur, and noise benchmarks. \textit{DRSformer} \cite{drsformer} later applied a sparse top-$k$ attention mechanism specifically tuned for rain streak removal, filtering out irrelevant feature interactions and improving deraining quality further. \textit{NAFNet} \cite{nafnet} demonstrated that nonlinear activation functions could be removed entirely from CNN-based restorers, achieving state-of-the-art deblurring and denoising results while substantially reducing computational cost, establishing a strong efficiency-oriented baseline for the field.
Although these methods demonstrate strong restoration performance, their effectiveness on individual degradation benchmarks does not necessarily translate to scenarios involving multiple simultaneous degradations. Selecting the appropriate specialist requires prior knowledge of the degradation type, and applying them in sequence forfeits the flexibility of a unified solution \cite{airnet}.

\subsection{Transformer-Based Restoration}
The Transformer architecture \cite{transformer}, originally proposed for natural language processing, introduced self-attention as a mechanism for modeling long-range dependencies without the locality constraints of convolution. Its adoption for vision tasks \cite{vit} demonstrated that attention-based models could match or exceed convolutional networks on image understanding benchmarks, motivating their application to low-level vision. \textit{Restormer} \cite{restormer} demonstrated that applying multi-head self-attention across feature channels rather than spatial positions scales efficiently to high-resolution images while capturing long-range dependencies critical for structured degradations such as rain streaks and haze gradients. \textit{Uformer} \cite{uformer} built on this direction by combining a hierarchical U-Net encoder-decoder with locally-enhanced window-based self-attention, achieving strong performance with fewer parameters than global attention models. \textit{Swin Transformer} \cite{swin} introduced windowed self-attention with shifted windows, restricting attention to local spatial windows while propagating global context through hierarchical layer stacking; \textit{SwinIR} \cite{swinir} adapted this design specifically for image restoration tasks including super-resolution and denoising.
Despite these advances, applying attention uniformly across all feature resolutions can introduce unnecessary computational overhead. This motivates architectures that selectively combine lightweight local operations, window-based attention, and frequency-domain processing according to feature resolution. \textit{FourRestore} follows this approach, using local channel processing at high resolutions, window-based attention at intermediate resolutions, and adaptive spectral processing at the deepest resolution.

\subsection{All-in-One and Composite-Degradation Restoration}

A growing line of work addresses multiple degradation types within a single model. \textit{AirNet} \cite{airnet} and \textit{TransWeather} \cite{transweather} demonstrated that a single network can handle diverse weather degradations by learning degradation-aware representations, with subsequent work extending this paradigm through learned prompt embeddings \cite{promptir}, explicit scene-type conditioning \cite{wgwsnet}, and ingredient-oriented reformulations that improve generalization to unseen degradation combinations \cite{idr}. \textit{FPro} \cite{fpro} further investigates frequency-based representations for image restoration, demonstrating strong reconstruction performance across degradation conditions. While \textit{FPro} emphasizes restoration fidelity, its larger architecture motivates exploring more compact alternatives that balance reconstruction quality and trainable model complexity.
\textit{OneRestore} \cite{onerestore} addresses composite degradations through scene-conditioned cross-attention, combining degradation descriptors with visual features to guide restoration. Its composite-degradation contrastive objective further encourages discrimination between degradation types. Evaluated on CDD-11, \textit{OneRestore} provides the foundational scene-conditioned framework upon which \textit{FourRestore} builds.
More recently, \textit{OmniRestore} \cite{njoku2026omnirestore} explored multimodal guidance for image restoration, incorporating textual and visual representations to support degradation-aware processing. Its leading restoration performance on CDD-11 and use of complementary guidance modalities motivate investigating multimodal conditioning within a lightweight restoration architecture.
Building on \textit{OneRestore}'s scene-conditioned restoration framework, \textit{FourRestore} introduces a resolution-aware backbone that combines local channel processing, window-based attention, and adaptive frequency-domain feature extraction. Rather than relying solely on direct Fourier substitution, the proposed architecture incorporates scene-conditioned spectral prototype routing to adaptively process composite degradations while reducing the number of trainable parameters.

\subsection{Frequency-Domain Feature Extraction}

The Fourier transform decomposes an image into frequency components, separating patterns by their spatial frequency. Frequency-domain representations have been shown to be particularly informative for image restoration: degradations such as rain and haze tend to manifest in predictable ways in the amplitude spectrum, and penalizing errors in the frequency domain provides a complementary training signal to pixel-level reconstruction losses \cite{fourmer}. \textit{FFTformer} \cite{fftformer} reformulated transformer self-attention as element-wise multiplication in the frequency domain for image deblurring, substantially reducing computational cost relative to standard dot-product attention. \textit{SFHformer} \cite{sfhformer} extended this paradigm with a dual spatial-frequency hybrid structure evaluated across ten restoration tasks, including deraining, dehazing, and desnowing, validating the generality of frequency-domain priors across diverse degradation types.

More recently, \textit{AdaIR} \cite{adair} introduced adaptive frequency learning for all-in-one image restoration, using degradation-aware frequency filtering to improve restoration across diverse corruption types. Unlike \textit{AdaIR}, which emphasizes adaptive frequency filtering, \textit{FourRestore} investigates lightweight, resolution-aware processing with scene-conditioned spectral prototype routing for composite degradations.
Frequency-domain restoration also requires consideration of the distinct roles of spectral amplitude and phase. While amplitude characterizes the strength of different frequency components, phase carries important information about spatial structure and feature alignment. Similarly, low-frequency components generally capture broad illumination and contrast variations, whereas high-frequency components represent edges, textures, and fine spatial details. These complementary characteristics motivate adaptive frequency processing rather than applying identical transformations across the entire spectrum.

Prior work has demonstrated that Fourier-domain feature processing enables global spatial interactions with lower computational complexity than conventional spatial attention mechanisms \cite{fourmer, fftformer}. However, directly applying frequency-domain operations may not adequately account for the distinct spectral characteristics of different degradations, particularly when multiple degradations occur simultaneously. Building on these insights, \textit{FourRestore} introduces adaptive low- and high-frequency decomposition, scene-conditioned spectral prototype routing, and learned amplitude and phase corrections. By combining these operations with resolution-aware spatial processing and local feature preservation, \textit{FourRestore} investigates how frequency-domain representations can support efficient restoration across diverse composite degradation conditions.

\section{Methodology}\label{sec:method}

\subsection{Overview}

\textit{FourRestore} is a lightweight scene-conditioned network for restoring images affected by single and composite degradations. Given a degraded image $\mathbf{I}_{d}\in\mathbb{R}^{3\times H\times W}$ and a scene descriptor $\mathbf{q}\in\mathbb{R}^{324}$, the restoration network predicts
\begin{equation}
    \widehat{\mathbf{I}}=\mathcal{R}_{\theta}(\mathbf{I}_{d},\mathbf{q}).
\end{equation}

\begin{figure*}[t]
\centering
\includegraphics[width= 0.92 \linewidth]{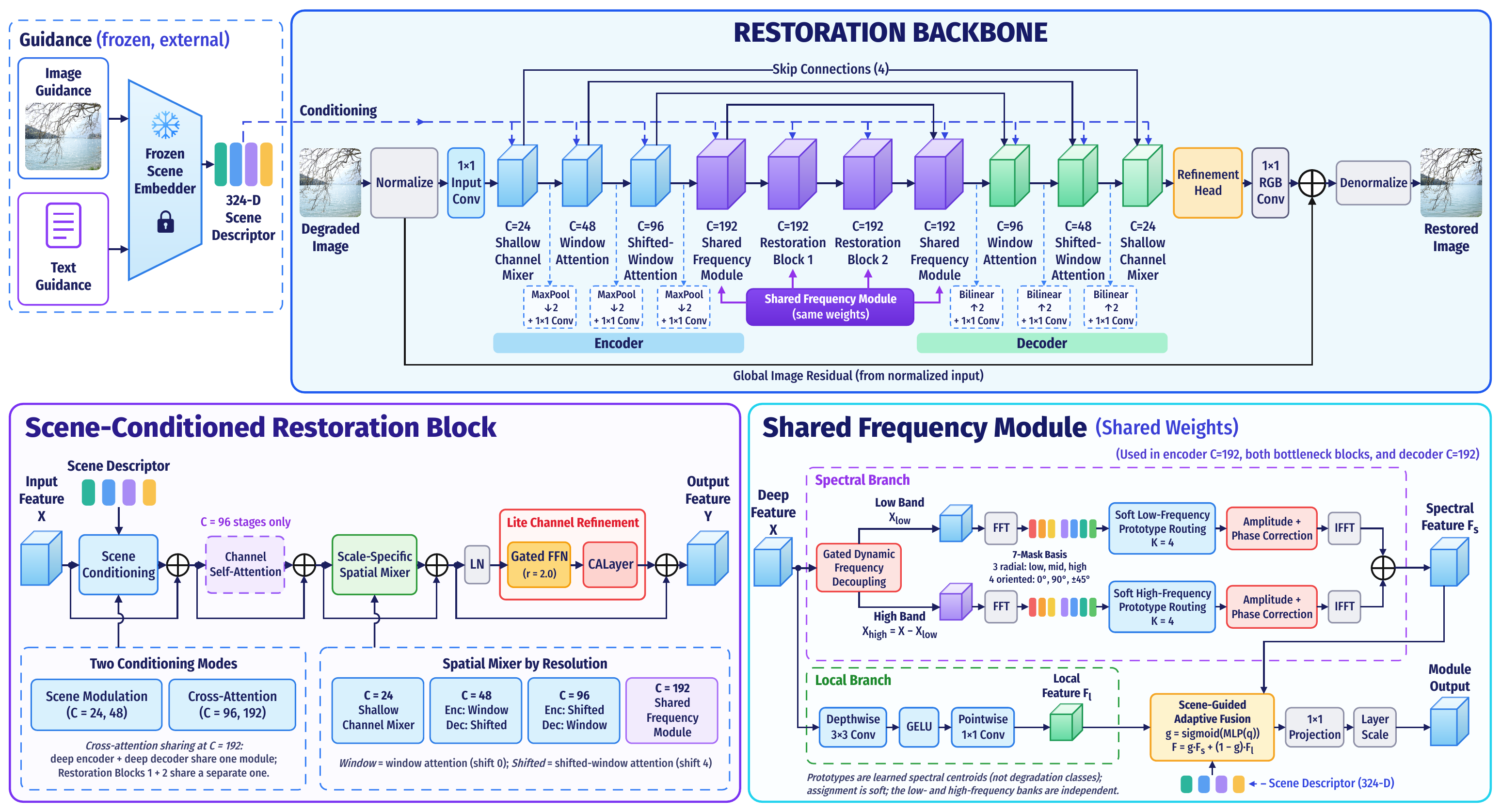}
\caption{\textit{FourRestore} architecture. A frozen guidance encoder produces a 324-dimensional scene descriptor that conditions a four-level restoration backbone. The same frequency-module weights are used in the deepest encoder block, both bottleneck blocks, and the deepest decoder block.}
\label{fig:architecture}
\end{figure*}

As shown in Fig.~\ref{fig:architecture}, the backbone uses local channel processing at the highest resolution, window attention at intermediate resolutions, and frequency-domain processing at the deepest resolution. Its shared frequency module dynamically separates low- and high-frequency features, routes them through learned spectral prototypes, and applies scene-dependent amplitude and phase corrections. A parallel local branch preserves spatial detail before the local and spectral features are adaptively fused.

\vspace{-0.12cm}

\subsection{Resolution-Aware Restoration Backbone}
\label{sec:backbone}

The degraded image is normalized as $\mathbf{I}_{n}=2\mathbf{I}_{d}-1$ and projected to 24 channels by a $1\times1$ convolution. The encoder has four stages with channel dimensions $\{24,48,96,192\}$. Each transition applies $3\times3$ max pooling with stride two followed by a $1\times1$ channel projection. Two restoration blocks operate at the 192-channel bottleneck. The decoder uses bilinear upsampling followed by $1\times1$ projection, and combines each decoder feature with the corresponding encoder feature by addition.

Each restoration block contains scene conditioning, resolution-specific feature processing, and lightweight channel refinement, with a residual connection around each operation. \textit{Restormer}-style transposed channel self-attention is additionally applied at the 96-channel encoder and decoder stages.

\paragraph{Resolution-specific feature processing.}
At 24 channels, a depthwise $3\times3$ convolution followed by squeeze-and-excitation channel attention provides inexpensive local and channel processing. At 48 and 96 channels, \textit{FourRestore} uses $8\times8$ window attention with relative positional bias. The encoder uses regular windows at 48 channels and windows shifted by four pixels at 96 channels; the decoder uses regular windows at 96 channels and shifted windows at 48 channels. At 192 channels, features are processed by the frequency module described in Sec.~\ref{sec:spectral}. A single instance of this module is reused in the deepest encoder block, both bottleneck blocks, and the deepest decoder block, so all four applications share its parameters.

\paragraph{Lightweight channel refinement.}
Every restoration block ends with a gated depthwise feed-forward branch. A $1\times1$ convolution expands the channel dimension by a factor of 2.0, and a depthwise $3\times3$ convolution produces two feature groups whose interaction is
\begin{equation}
    \mathbf{G}=\operatorname{GELU}(\mathbf{X}_{1})\odot\mathbf{X}_{2}.
\end{equation}
A second $1\times1$ convolution restores the original dimension, after which a channel-attention layer recalibrates the feature. The feed-forward and channel-attention operations form one refinement branch under a single residual connection.

\subsection{Scene Conditioning}
\label{sec:conditioning}

The descriptor $\mathbf{q}$ conditions every restoration block. At the 24- and 48-channel stages, it predicts feature-wise affine parameters:
\begin{equation}
    \mathcal{C}_{l}(\mathbf{X},\mathbf{q})
    =\boldsymbol{\gamma}_{l}\odot\mathbf{X}+\boldsymbol{\beta}_{l},
    \qquad
    [\boldsymbol{\gamma}_{l},\boldsymbol{\beta}_{l}]=\mathbf{W}_{l}\mathbf{q}.
\end{equation}
The projections are initialized to zero and shared between the encoder and decoder at the corresponding channel dimension.

At the 96- and 192-channel stages, \textit{FourRestore} uses the scene-conditioned cross-attention operation of \textit{OneRestore}~\cite{onerestore}. The descriptor supplies the query, while the visual feature supplies keys and values through pointwise and depthwise convolutions:
\begin{equation}
    \operatorname{CrossAttn}(\mathbf{X},\mathbf{q})
    =\operatorname{Softmax}\!\left(
    \overline{\mathbf{Q}}\,\overline{\mathbf{K}}^{\top}
    \odot\boldsymbol{\tau}\right)\mathbf{V},
\end{equation}
where $\overline{\mathbf{Q}}$ and $\overline{\mathbf{K}}$ are $\ell_{2}$-normalized and $\boldsymbol{\tau}$ is a learned per-head temperature. The 96-channel encoder and decoder use separate cross-attention modules. At 192 channels, the deepest encoder and decoder share one cross-attention module, while the two bottleneck blocks share a second module.

\subsection{Gated Dual-Band Spectral Prototype Routing}
\label{sec:spectral}

The shared frequency module contains spectral and local branches. Given a deep feature $\mathbf{X}$, a lightweight controller predicts normalized $3\times3$ kernels for eight channel groups. These kernels produce an adaptive low-frequency component, and the complementary residual defines the high-frequency component:
\begin{equation}
    \mathbf{X}_{L}=\mathbf{K}(\mathbf{X})*\mathbf{X},
    \qquad
    \mathbf{X}_{H}=\mathbf{X}-\mathbf{X}_{L}.
\end{equation}
This complementary construction retains the information in the original feature without requiring a second dynamic filter.

For each band $b\in\{L,H\}$, an orthonormal real two-dimensional Fourier transform produces $\mathbf{Z}_{b}=\mathcal{F}_{r}(\mathbf{X}_{b})$, with log amplitude $\mathbf{A}_{b}=\log(1+|\mathbf{Z}_{b}|)$. Seven normalized masks summarize the spectrum: three radial masks cover low, middle, and high spatial frequencies, while four high-frequency masks represent orientations centred at $0^{\circ}$, $90^{\circ}$, $45^{\circ}$, and $-45^{\circ}$. Mask-weighted average log amplitudes form a seven-dimensional statistic $\mathbf{s}_{b}$.

The spectral statistic and scene descriptor are projected into a 32-dimensional routing space:
\begin{equation}
    \mathbf{z}_{b}=\operatorname{Norm}\!\left(
    f_{b}([\mathbf{q};\mathbf{s}_{b}])\right).
\end{equation}
The low- and high-frequency bands have separate routing banks, each containing $K=4$ learnable centroids. The assignment to prototype $k$ is
\begin{equation}
    p_{b,k}=
    \frac{\exp\!\left(-\|\mathbf{z}_{b}-\mathbf{c}_{b,k}\|_{2}^{2}/T_b+a_{b,k}\right)}
    {\sum_{j=1}^{K}\exp\!\left(-\|\mathbf{z}_{b}-\mathbf{c}_{b,j}\|_{2}^{2}/T_b+a_{b,j}\right)},
\end{equation}
where $T_b$ and $a_{b,k}$ are learned temperature and bias terms. The prototypes are learned jointly with the restoration network and are not assigned fixed degradation labels. Soft routing allows several spectral patterns to contribute when degradations are composite.

Each prototype contains channel-aware amplitude and phase correction atoms defined over the seven masks. Their routing-weighted combinations, $\Delta\mathbf{A}_{b}$ and $\Delta\boldsymbol{\Phi}_{b}$, modify the spectrum as
\begin{align}
    \widehat{\mathbf{A}}_{b}
    &=\operatorname{expm1}\!\left(
    [\mathbf{A}_{b}+\tanh(\Delta\mathbf{A}_{b})]_{+}\right),\\
    \widehat{\boldsymbol{\Phi}}_{b}
    &=\angle\mathbf{Z}_{b}+0.25\tanh(\Delta\boldsymbol{\Phi}_{b}).
\end{align}
The corrected low- and high-frequency features are reconstructed by inverse Fourier transform and summed to obtain the spectral feature $\mathbf{F}_{s}$.

In parallel, a depthwise-separable convolutional branch produces a local feature $\mathbf{F}_{l}$. A descriptor-conditioned gate fuses the two branches:
\begin{equation}
    g=\sigma(\operatorname{MLP}(\mathbf{q})),\qquad
    \mathbf{F}=\mathbf{W}_{p}\!\left[g\mathbf{F}_{s}+(1-g)\mathbf{F}_{l}\right],
\end{equation}
where $\mathbf{W}_{p}$ is a $1\times1$ projection. A learned channel-wise layer scale controls the contribution of $\mathbf{F}$ to the residual path.

\subsection{Guidance and Reconstruction}
\label{sec:guidance}

Let $y$ denote the ground-truth CDD-11 degradation label associated with $\mathbf{I}_{d}$. We evaluate two guidance configurations. \textbf{\textit{FourRestore-S}} passes $y$ through the frozen \textit{OneRestore} text encoder~\cite{onerestore} to obtain $\mathbf{q}\in\mathbb{R}^{324}$. Only the 2.242M-parameter restoration backbone is optimized; the frozen guidance encoder is excluded from this count, following the parameter-reporting convention used for OneRestore.

\textbf{\textit{FourRestore-M}} combines the label with visual evidence from the degraded image. A frozen \textit{OmniRestore} encoder~\cite{njoku2026omnirestore} produces 512-dimensional text and image descriptors:
\begin{equation}
    \mathbf{q}=\mathbf{W}_{f}\!\left[
    E_{\mathrm{Omni}}^{\mathrm{text}}(y);
    E_{\mathrm{Omni}}^{\mathrm{image}}(\mathbf{I}_{d})
    \right]+\mathbf{b}_{f}.
\end{equation}
The trainable fusion projection maps the concatenated 1024-dimensional descriptor to 324 dimensions and contains 0.332M parameters. \textit{FourRestore-M} therefore has 2.574M trainable parameters, excluding the frozen guidance encoder, and 19.010M total parameters including it.

The decoder output is refined, projected to RGB, and added to the normalized input before conversion back to $[0,1]$:
\begin{equation}
    \widehat{\mathbf{I}}
    =\frac{\mathbf{I}_{n}+
    \mathcal{H}_{\mathrm{out}}(\mathcal{H}_{\mathrm{ref}}(\mathbf{D}_{1}))+1}{2}.
\end{equation}

\subsection{Training Objective}
\label{sec:objective}

The training objective combines spatial reconstruction, Fourier amplitude and phase consistency, and routing regularization:
\begin{equation}
    \mathcal{L}=\mathcal{L}_{\mathrm{sp}}
    +\lambda_f\mathcal{L}_{\mathrm{amp}}
    +\lambda_{\phi}\mathcal{L}_{\mathrm{phase}}
    +\lambda_r\mathcal{L}_{\mathrm{route}}.
\end{equation}
Here, $\mathcal{L}_{\mathrm{sp}}$ is the smooth-$L_1$ distance between the restored and clean images, $\mathcal{L}_{\mathrm{amp}}$ is the $L_1$ distance between their log Fourier amplitudes, and $\mathcal{L}_{\mathrm{phase}}$ is an amplitude-weighted circular phase distance. The routing term discourages collapsed prototype use by promoting centroid and correction-atom diversity, balanced utilization across a batch, and a normalized per-sample assignment entropy close to 0.60. We set $\lambda_f=0.05$, $\lambda_{\phi}=0.1$, and $\lambda_r=0.001$.

\subsection{Architectural Investigation}
\label{sec:variants}

In addition to the resolution-aware \textit{FourRestore} backbone, we examined four wider feature-processing configurations derived from the scene-conditioned encoder--decoder framework. All retain scene cross-attention and use Fourier Channel Evolution (FCE) for channel processing. FCE transforms the feature to the Fourier domain, applies $1\times1$ convolutions to the real and imaginary components, reconstructs it by inverse Fourier transform, and fuses the result with the block input.

The configurations differ in the operation preceding FCE. \textbf{\textit{FourRestore-FPE}} uses a Fourier Prior Embedded (FPE) block whose Fourier Spatial Interaction (FSI) operation applies depthwise convolution separately to the real and imaginary spectral components before inverse transformation. The reconstructed feature is fused with a partially normalized copy of the input through a $1\times1$ convolution. \textbf{\textit{FourRestore-Channel}} uses depthwise local filtering followed by squeeze-and-excitation channel attention. \textbf{\textit{FourRestore-Self}} uses the \textit{Restormer}-style transposed multi-head self-attention adopted by \textit{OneRestore}, whereas \textbf{\textit{FourRestore-Swin}} uses window-based self-attention with relative positional bias.

These configurations use channel dimensions $\{32,64,128,256\}$ and jointly optimize their scene embedders and restoration networks. They differ from \textit{FourRestore-S} and \textit{FourRestore-M} in backbone width, feature-processing design, guidance training, and training objective. They are therefore presented as an architectural investigation rather than as controlled component ablations. Each is trained with smooth-$L_1$ reconstruction and amplitude--phase frequency supervision weighted by $\lambda_f=0.1$.

\section{Experiments}
\label{sec:experiments}

\subsection{Dataset and Experimental Setup}

We evaluated \textit{FourRestore} on the official CDD-11~\cite{onerestore} splits, comprising 13{,}013 training pairs and 2{,}200 test pairs across 11 combinations of low light, haze, rain, and snow. Each test category contains 200 images, and all images are processed at $256\times256$ resolution.

\textit{FourRestore} uses channel dimensions $\{24,48,96,192\}$ and four spectral prototypes. \textit{FourRestore-S} employs the frozen \textit{OneRestore} embedder, whereas \textit{FourRestore-M} uses the frozen \textit{OmniRestore} embedder with a trainable 1024-to-324-dimensional fusion projection. Both models are trained for 120 epochs using Adam, a batch size of 4, an initial learning rate of $10^{-4}$, and learning-rate decay every 30 epochs. We set $\lambda_f=0.05$, $\lambda_{\phi}=0.1$, and $\lambda_r=0.001$. Since CDD-11 provides no official validation split, we used a held-out subset of the training data for checkpoint selection based on validation PSNR. The official test partition is reserved for final evaluation. Training was performed in PyTorch on NVIDIA H100 GPUs. Unless otherwise specified, parameter counts exclude frozen guidance encoders; complete model footprints are reported in Section 4.6. Latency is measured on $256\times256$ inputs over 100 CUDA-synchronized runs and is reported only for the proposed models because the baselines use different implementations and timing protocols.

We report peak signal-to-noise ratio (PSNR), structural similarity (SSIM), and learned perceptual image patch similarity (LPIPS)~\cite{lpips}. Higher PSNR and SSIM indicate better reconstruction fidelity, whereas lower LPIPS indicates greater perceptual similarity to the clean target. Parameter count is reported in millions of trainable parameters.

\subsection{Comparison with Existing Methods}

Table~\ref{tab:main_results} combines published results for broad coverage with selected baseline reproductions for evaluation under a common protocol, including LPIPS. Missing LPIPS values were not reported by the corresponding publications and are not estimated.

\begin{table*}[t]
\centering
\caption{Comparison on the CDD-11 test set. 
$^{*}$ denotes official results reported in the corresponding publication, while $^{\dagger}$ denotes results reproduced under our evaluation pipeline. A dash indicates that the original publication did not report LPIPS on CDD-11. Best and second-best values are shown in \textbf{bold} and \underline{underline}, respectively. Parameter counts follow the respective sources' reporting conventions; FourRestore counts exclude frozen guidance encoders.}
\label{tab:main_results}
\setlength{\tabcolsep}{6pt}
\renewcommand{\arraystretch}{1.08}
\scalebox{0.6358}{
\begin{tabular}{lccccc}
\toprule
Method & Venue & Params (M)
& PSNR (dB) $\uparrow$
& SSIM $\uparrow$
& LPIPS $\downarrow$ \\
\midrule

\textit{MIRNet}$^{*}$~\cite{mirnet}
& ECCV 2020 & 31.79 & 25.97 & 0.8474 & -- \\

\textit{MPRNet}$^{*}$~\cite{mprnet}
& CVPR 2021 & 15.74 & 25.47 & 0.8555 & -- \\

\textit{MIRNetv2}$^{*}$~\cite{mirnetv2}
& TPAMI 2023 & 5.86 & 25.37 & 0.8335 & -- \\

\textit{Restormer}$^{*}$~\cite{restormer}
& CVPR 2022 & 26.13 & 26.99 & 0.8646 & -- \\

\textit{DGUNet}$^{*}$~\cite{dgunet}
& CVPR 2022 & 17.33 & 26.92 & 0.8559 & -- \\

\textit{NAFNet}$^{*}$~\cite{nafnet}
& ECCV 2022 & 17.11 & 24.13 & 0.7964 & -- \\

\textit{AirNet}$^{*}$~\cite{airnet}
& CVPR 2022 & 8.93 & 23.75 & 0.8140 & -- \\

\textit{TransWeather}$^{*}$~\cite{transweather}
& CVPR 2022 & 21.90 & 23.13 & 0.7810 & -- \\

\textit{WeatherDiff}$^{*}$~\cite{weatherdiff}
& TPAMI 2023 & 82.96 & 22.49 & 0.7985 & -- \\

\textit{SRUDC}$^{*}$~\cite{srudc}
& ICCV 2023 & 6.80 & 27.64 & 0.8600 & -- \\

\textit{Fourmer}$^{*}$~\cite{fourmer}
& ICML 2023 & 0.55 & 23.44 & 0.7885 & -- \\

\textit{PromptIR}$^{*}$~\cite{promptir}
& NeurIPS 2023 & 38.45 & 25.90 & 0.8499 & -- \\

\textit{WGWSNet}$^{*}$~\cite{wgwsnet}
& CVPR 2023 & 25.76 & 26.96 & 0.8626 & -- \\

\textit{OKNet}$^{*}$~\cite{oknet}
& AAAI 2024 & 4.72 & 26.33 & 0.8605 & -- \\

\midrule

\textit{OneRestore}$^{*}$~\cite{onerestore}
& ECCV 2024 & 5.98 & 28.72 & 0.8821 & -- \\

\textit{OneRestore}$^{\dagger}$~\cite{onerestore}
& ECCV 2024 & 5.98 & 28.14 & 0.8752 & \underline{0.1169} \\

\textit{FPro}$^{\dagger}$~\cite{fpro}
& ECCV 2024 & 22.30 & \underline{29.78} & \underline{0.8911}
& \textbf{0.1055} \\

\midrule

\textit{AdaIR}$^{*}$~\cite{adair}
& ICLR 2025 & 28.77 & 28.54 & 0.8779 & -- \\

\textit{AdaIR}$^{\dagger}$~\cite{adair}
& ICLR 2025 & 28.77 & 27.23 & 0.8596 & 0.1437 \\

\textit{M2Restore}$^{*}$~\cite{m2restore}
& TIP 2025 & 47.50 & 27.38 & 0.8614 & -- \\

\textit{OmniRestore}$^{*}$~\cite{njoku2026omnirestore}
& CVPRW 2026 & 2.60 & \textbf{29.86} & \textbf{0.9244} & -- \\

\midrule

\textit{FourRestore-S}
& -- & 2.242 & 27.57 & 0.8614 & 0.1313 \\

\textit{FourRestore-M}
& -- & 2.574 & 27.64 & 0.8610 & 0.1311 \\

\bottomrule
\end{tabular}%
}
\end{table*}

Table~\ref{tab:main_results} compares \textit{FourRestore} with reported CDD-11 results and reproduced baselines. \textit{OmniRestore} gives the highest reported PSNR and SSIM, while reproduced \textit{FPro} reaches 29.78~dB with 22.30M parameters. \textit{FourRestore-M} achieves 27.64~dB with 2.574M trainable parameters, reducing the parameter count by 57.0\% relative to reproduced \textit{OneRestore}, with a 0.50-dB PSNR difference. \textit{FourRestore-S} uses 2.242M parameters, 62.5\% fewer than \textit{OneRestore}, and reaches 27.57~dB.

\textit{FourRestore-M} improves PSNR by 0.07~dB and LPIPS by 0.0002 over \textit{FourRestore-S}, whereas \textit{FourRestore-S} retains a 0.0004 SSIM advantage. Thus, multimodal guidance provides a modest benefit, while the compact restoration backbone accounts for most of the performance.

\subsection{Architectural Investigation}

\begin{table*}[t]
\centering
\caption{Architectural investigation within the \textit{FourRestore} family. The wider \textit{FourRestore-FPE}, \textit{FourRestore-Channel}, \textit{FourRestore-Self}, and \textit{FourRestore-Swin} configurations jointly train their embedders and restoration networks, whereas the prototype-based configurations use frozen guidance encoders. Counts include jointly trained embedders but exclude frozen guidance encoders.}
\label{tab:architecture_results}
\setlength{\tabcolsep}{4pt}
\renewcommand{\arraystretch}{1.08}
\scalebox{0.758}{
\begin{tabular}{cccccccc}
\toprule
Model & Principal feature processing & Guidance & Embedder training & Params (M) & PSNR $\uparrow$ & SSIM $\uparrow$ & LPIPS $\downarrow$ \\
\midrule
\textit{FourRestore-FPE} & FSI + FCE & Scene descriptor & Joint & 4.07 & 25.74 & 0.8367 & 0.1856 \\
\textit{FourRestore-Channel} & Local/channel attention + FCE & Scene descriptor & Joint & 3.84 & 25.49 & 0.8347 & 0.1833 \\
\textit{FourRestore-Self} & Transposed self-attention + FCE & Scene descriptor & Joint & 4.70 & 26.44 & 0.8402 & 0.1720 \\
\textit{FourRestore-Swin} & Window attention + FCE & Scene descriptor & Joint & 4.69 & 26.87 & 0.8485 & 0.1598 \\
\midrule
\textit{FourRestore-Prototype} & Resolution-aware + prototype routing & Text & Frozen & \textbf{2.200} & 27.55 & 0.8607 & 0.1322 \\
\textit{FourRestore-S} & GDD + dual-band prototype routing & Text & Frozen & 2.242 & 27.57 & \textbf{0.8614} & 0.1313 \\
\textit{FourRestore-M} & GDD + dual-band prototype routing & Text + image & Frozen & 2.574 & \textbf{27.64} & 0.8610 & \textbf{0.1311} \\
\bottomrule
\end{tabular}}
\end{table*}

Table~\ref{tab:architecture_results} summarizes the \textit{FourRestore} design investigation. Among the wider configurations, \textit{FourRestore-Swin} performs best, improving \textit{FourRestore-FPE} by 1.13~dB. The compact prototype backbone further improves PSNR to 27.55~dB while reducing the parameter count from 4.69M to 2.200M. The combined GDD and dual-band routing configuration yields a modest 0.02~dB improvement over \textit{FourRestore-Prototype}, while multimodal guidance adds 0.07~dB using a different pretrained encoder.

The wider configurations differ from the final models in backbone width, guidance training, and objective and are therefore architectural investigations rather than strict additive ablations. The closest controlled comparison is between \textit{FourRestore-Prototype} and \textit{FourRestore-S}, which share the compact backbone and frozen text guidance.

\subsection{Per-Degradation Analysis}

\begin{table*}[t]
\centering
\caption{Per-degradation PSNR (dB) on CDD-11. All values are computed over
200 test images per category. Best and second-best results are shown in
\textbf{bold} and \underline{underline}, respectively.}
\label{tab:per_degradation}
\setlength{\tabcolsep}{4pt}
\renewcommand{\arraystretch}{1.06}
\scalebox{0.702}{
\begin{tabular}{lccccccc}
\toprule
Degradation & \textit{AdaIR} & \textit{FPro} & \textit{OneRestore}
& \textit{OmniRestore} & \textit{FourRestore-Swin}
& \textit{FourRestore-S} & \textit{FourRestore-M} \\
\midrule
Haze
& 29.32 & \underline{34.67} & 32.43 & \textbf{34.92}
& 30.11 & 31.72 & 31.94 \\

Rain
& 32.49 & \textbf{34.24} & 32.08 & \underline{34.14}
& 30.62 & 31.95 & 31.90 \\

Snow
& 32.75 & \underline{36.30} & 32.95 & \textbf{36.55}
& 31.18 & 31.88 & 32.02 \\

Haze + Rain
& 27.80 & \underline{31.05} & 28.96 & \textbf{31.15}
& 27.70 & 28.24 & 28.40 \\

Haze + Snow
& 27.28 & \underline{32.13} & 29.45 & \textbf{32.28}
& 28.38 & 28.32 & 28.44 \\

Low
& 26.47 & \underline{27.26} & 26.64 & \textbf{27.31}
& 25.39 & 26.32 & 26.37 \\

Low + Haze
& 25.05 & \underline{26.71} & 26.13 & \textbf{26.76}
& 24.87 & 25.53 & 25.57 \\

Low + Rain
& 25.23 & \underline{26.54} & 25.75 & \textbf{26.57}
& 24.75 & 25.31 & 25.35 \\

Low + Snow
& 24.93 & \underline{26.45} & 25.38 & \textbf{26.47}
& 24.39 & 24.94 & 24.93 \\

Low + Haze + Rain
& 24.00 & \underline{26.06} & 24.92 & \textbf{26.09}
& 24.12 & 24.55 & 24.63 \\

Low + Haze + Snow
& 24.17 & \underline{26.12} & 24.87 & \textbf{26.17}
& 24.05 & 24.51 & 24.45 \\
\midrule
Overall
& 27.23 & \underline{29.78} & 28.14 & \textbf{29.86}
& 26.87 & 27.57 & 27.64 \\
\bottomrule
\end{tabular}}
\end{table*}

Table~\ref{tab:per_degradation} shows that \textit{OmniRestore} achieves the highest PSNR in 10 of 11 categories, while \textit{FPro} leads on rain and ranks second overall. \textit{FourRestore-M} outperforms \textit{FourRestore-S} in eight categories, particularly haze and composite haze conditions, whereas \textit{FourRestore-S} is slightly stronger on rain and two low-light mixtures. This confirms that multimodal guidance provides a small but nonuniform benefit.

\textit{FourRestore-M} improves upon \textit{FourRestore-Swin} in every category and by 0.77~dB overall, despite using fewer parameters. The smaller gains on low-light mixtures indicate that illumination recovery remains more challenging than weather removal on CDD-11.

\subsection{Qualitative Comparison}

\begin{figure*}[t]
\centering
\includegraphics[width= 0.9250\textwidth]
{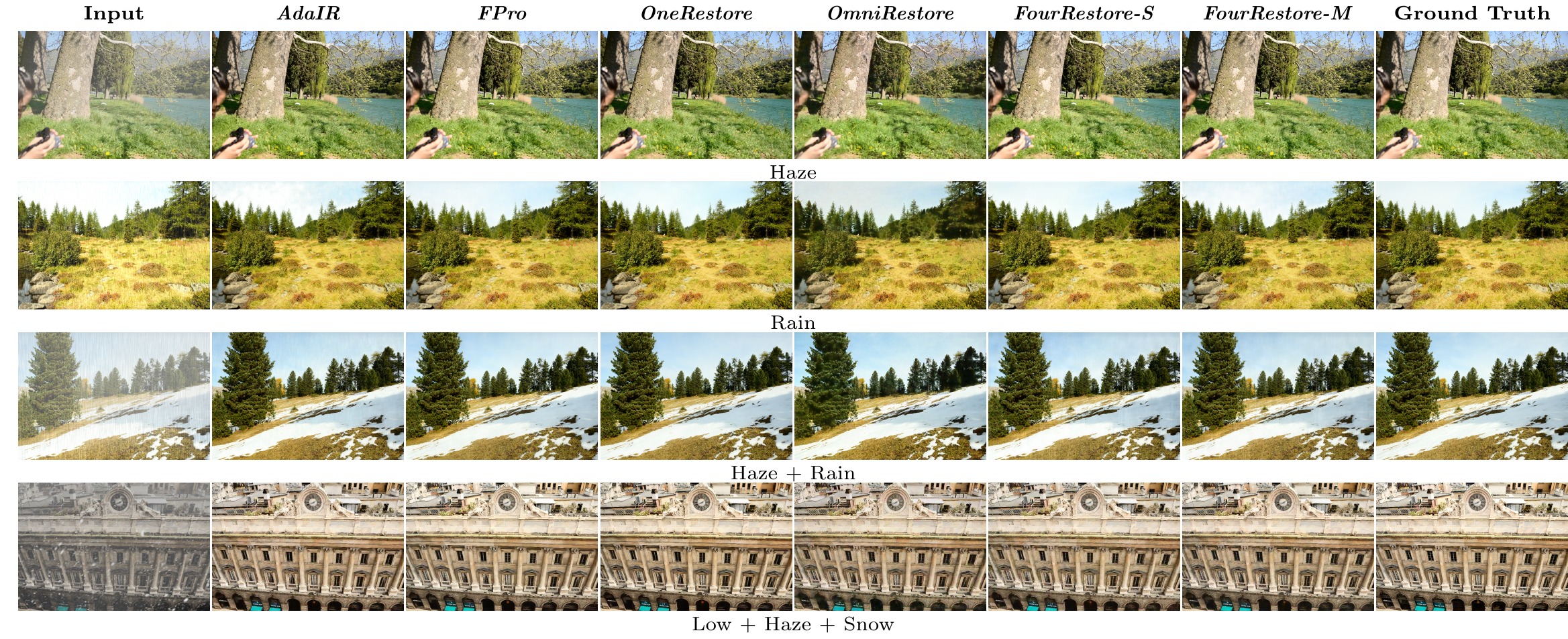}
\caption{Qualitative comparison on representative CDD-11 degradations.
The examples include single and composite weather conditions and a challenging
low-light composite.}
\label{fig:qualitative}
\end{figure*}

Fig.~\ref{fig:qualitative} compares \textit{FourRestore-S} and \textit{FourRestore-M} with \textit{AdaIR}, \textit{FPro}, \textit{OneRestore}, and \textit{OmniRestore} on representative single and composite degradations. All methods remove substantial weather corruption, although differences remain in residual haze and rain, contrast recovery, color consistency, and fine-detail preservation. The low+haze+snow example further illustrates the difficulty of simultaneously correcting poor illumination and multiple weather effects.

\subsection{Guidance and Efficiency}

\textit{FourRestore-S} contains 2.242M trainable parameters (14.378M including its frozen encoder), with backbone and end-to-end latencies of 31.19 and 31.46~ms. \textit{FourRestore-M} contains 2.574M trainable parameters (19.010M total), with corresponding latencies of 33.00 and 36.09~ms. These measurements are not directly comparable to published baseline timings because implementations and evaluation protocols differ.

For \textit{FourRestore-S}, text guidance reaches 27.57~dB compared with 26.69~dB for image guidance, despite a visual degradation-classification accuracy of 89.95\%. \textit{FourRestore-M} combines both representations but improves PSNR by only 0.07~dB, indicating limited aggregate benefit from the additional visual descriptor on CDD-11.

\subsection{Discussion and Limitations}

\textit{FourRestore} targets lightweight composite restoration rather than maximum reconstruction fidelity. Although \textit{OmniRestore} achieves 2.22~dB higher PSNR with a similarly sized reported restoration model, parameter-count conventions differ, limiting direct efficiency comparisons. \textit{FourRestore-S} and \textit{FourRestore-M} use 2.242M and 2.574M trainable parameters, respectively, while their complete footprints including frozen guidance encoders are 14.378M and 19.010M. These results highlight the importance of accounting for guidance overhead when evaluating lightweight restoration architectures.

At the time of this publication, CDD-11 is, to the best of our knowledge, the only publicly available paired benchmark specifically designed for composite restoration across systematic combinations of low light, haze, rain, and snow. It therefore provides the most appropriate setting for controlled comparison among composite-restoration methods. As CDD-11 has no official validation split, we use a held-out subset of the training data for checkpoint selection and reserve the official test set for final evaluation. Future work will extend this study to real-world and previously unseen degradation mixtures as suitable paired benchmarks become available, while broader deployment evaluation will consider computational complexity, peak memory, energy consumption, and resource-constrained hardware.

\section{Conclusion}
\label{sec:conclusion}

This work investigated lightweight architectural choices for
scene-conditioned composite image restoration. \textit{FourRestore} combines
resolution-aware spatial processing with shared dual-band frequency
modelling and soft spectral prototype routing. On CDD-11, \textit{FourRestore-S}
and \textit{FourRestore-M} achieve 27.57 and 27.64~dB with 2.242M and 2.574M
trainable parameters, respectively. Although they do not surpass the
strongest restoration baselines in absolute accuracy, they substantially
reduce the trainable parameter count relative to \textit{OneRestore} and improve
upon the wider \textit{FourRestore} configurations examined in the architectural investigation. The results suggest that combining resolution-aware processing with
adaptive spectral routing is a promising alternative to direct Fourier
substitution, while multimodal guidance provides only a modest
additional gain. Future work will examine
generalization to real-world and unseen degradation mixtures and evaluate
the architecture on resource-constrained hardware.


\balance

{
    \small
    \bibliographystyle{ieeenat_fullname}
    \bibliography{references}
}

\end{document}

%% file: preamble.tex
\usepackage{tikz}
\usetikzlibrary{backgrounds,positioning,fit,arrows.meta,calc}